\documentclass[10pt,twocolumn,letterpaper]{article}

\usepackage[pagenumbers]{cvpr} 

\usepackage{stfloats}
\usepackage{placeins}

\definecolor{cvprblue}{rgb}{0.21,0.49,0.74}
\usepackage[pagebackref,breaklinks,colorlinks,allcolors=cvprblue]{hyperref}
\usepackage{multirow} 
\def\confName{CVPR}
\def\confYear{2027}

\title{Do World Models Help Vision--Language Models Anticipate Driving Risks?}

\author{
Han Qi$^{1,*}$ \quad Wenhao Ding$^2$ \quad Shuhong Zheng$^3$ \quad Chaowei Xiao$^{2,4}$ \\
Xinshuo Weng$^2$ \quad Boris Ivanovic$^2$ \quad Marco Pavone$^{2,5}$ \quad Heng Yang$^{1,2}$ \quad Sushant Veer$^2$ \\
\\
$^1$Harvard University \quad $^2$NVIDIA \quad $^3$University of Toronto \\
$^4$Johns Hopkins University \quad $^5$Stanford University \\
Project Page: \url{https://han20192019.github.io/world-models-driving-risk/} \\
$^*$Work done during an internship at NVIDIA
}

\begin{document}
\maketitle

\begin{abstract}
Anticipating hazards gives autonomous vehicles time to respond and requires
both semantic scene understanding and prediction of how interactions may
evolve. Vision--language models (VLMs) offer semantic reasoning, while world
models (WMs) learn to predict future observations or representations. We
investigate whether combining these capabilities improves driving safety
assessment and which predictive representations are most useful. Our
study covers a broad range of WMs, including generative, like Cosmos Predict and Vista, and
representation-predictive models, such as VJEPA-2. In our experiments, where we predict whether a safety critical scenario will occur or not using only pre-event observations on the Nexar dashcam dataset, we show that predictive features contributed by WMs improve
safety assessment across all evaluated
WM--VLM pairings. This benefit also
transfers beyond the training dataset to unseen datasets. Our exploration of the design space to combine VLMs and WMs revealed that a simple latent-token concatenation achieves
performance comparable to image-space conditioning and supports
natural-language safety explanations. WM features improve F1 by 5.2--24.3 percentage points over matched VLM-only baselines across all nine WM--VLM pairings. Cosmos Predict + Qwen3-2B improves F1 over Qwen3-2B alone by up to 15.1 percentage points across three unseen datasets without target-dataset fine-tuning. These findings highlight the value of combining semantic reasoning and learned prediction for anticipatory driving safety.
\end{abstract}
\section{Introduction}

\begin{figure*}[!tbp]
  \centering
  \includegraphics[width=0.95\textwidth]{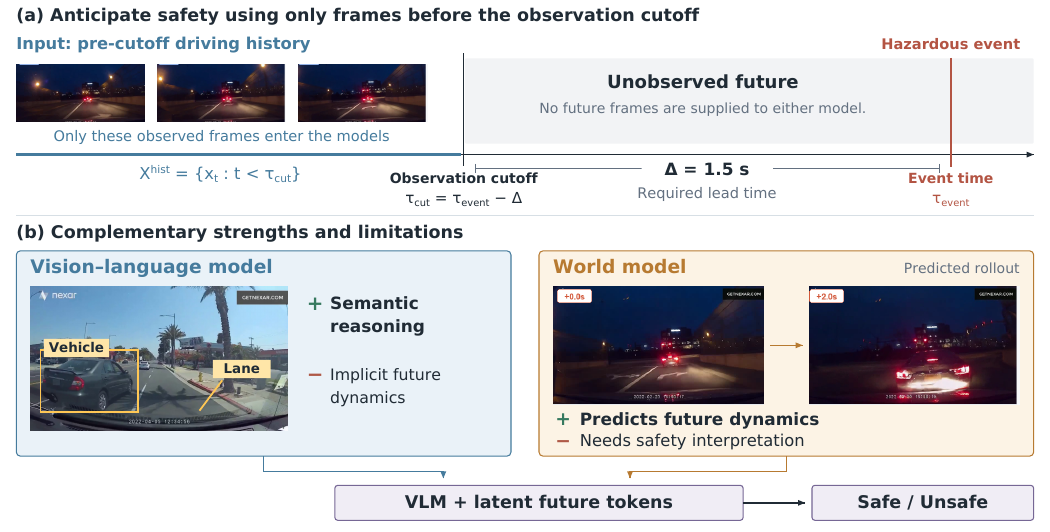}
  \caption{\textbf{Anticipatory driving safety.} (a) Both models observe only history ending $\Delta=1.5\,\mathrm{s}$ before the event; the lead-time interval and event remain unobserved. The timeline is schematic. (b) VLM semantic reasoning complements WM future prediction through latent future tokens.}
  \label{fig:01_motivation_teaser}
\end{figure*}

Safe driving requires anticipating how an ordinary scene could become
dangerous, for instance, a neighboring vehicle may merge into a closing gap or a pedestrian
near the road may step into the ego vehicle's path. Recognizing these risks
enables timely responses~\cite{suzuki2018anticipating,fang2019dada}. The challenge is to
connect current observations with how road users may interact in the imminent future.
Anticipatory safety assessment therefore calls for both semantic scene
understanding and future prediction
(Fig.~\ref{fig:01_motivation_teaser}).

Vision--language models (VLMs) and world models (WMs) offer complementary
ways to address this challenge. VLMs interpret traffic participants, road
context, and their relationships through semantic and language-based
reasoning~\cite{sima2024drivelm,tian2024drivevlm}. WMs learn to predict how
visual observations or representations evolve over
time~\cite{wang2024driving,min2024driveworld,qi2026gpc}. Combining these capabilities
could help a safety predictor reason about the consequences of an unfolding
interaction. Yet predictive ability alone does not establish safety value:
a VLM must be able to use the forecast to distinguish a developing hazard
from a benign maneuver.

We therefore ask: \emph{does combining VLM semantic reasoning with WM
prediction improve driving safety assessment?} Beyond whether prediction
helps, we ask what form that prediction should take. Future images offer a
visual forecast, while predictive latent features provide an alternative
representation of scene evolution. We also
ask whether the resulting benefits extend to unfamiliar driving data and
which kinds of interactions account for the gains.

We investigate these questions across a broad range of WMs, including
generative video models and models that predict latent
representations~\cite{nvidia2025worldsimulation,gao2024vista,assran2025v}.
We pair these WMs with VLMs of different capacities and compare each pairing
with its matched history-only baseline. A simple latent-token interface
concatenates predictive WM features with the VLM's observed visual context. The
interface also supports natural-language safety explanations. Throughout
the main evaluation, all visual inputs precede the event; predictions are
computed from observed history. For generative WMs, we additionally compare
latent-token fusion with image-space conditioning.

Predictive features improve safety assessment across every evaluated
WM--VLM pairing on the Nexar dataset~\cite{moura2025nexar} which contains dashcam footage of traffic conflicts and nominal driving. The benefits can also extend to unseen datasets,
although transfer depends on the WM backbone. Simple latent-token
concatenation achieves performance comparable to image-space conditioning. Lead-vehicle, merging, and braking cases contribute to the main scenarios where WM, VLM combination helps to correct the safety prediction system. Gains also extend to finer
safety distinctions and settings with supplied ego meta-actions.

\paragraph{Contributions.}
\begin{itemize}
    \item \textbf{Combining WMs and VLMs outperforms either alone.}
    On Nexar, fusion improves F1 and accuracy over both standalone
    baselines across the tested generative and representation-predictive WMs, (e.g., for Cosmos-2B + Qwen3-2B, F1 increases by 10.7 percentage points over
    VLM-only and 26.9 points over the WM-only safety head). Benefits extend to
    finer safety judgments and supplied ego meta-actions. The Cosmos-based
    pairing also improves on the VLM-only baseline on unseen datasets
    without target-dataset fine-tuning.
    \item \textbf{Latent-space fine-tuning offers an effective alternative to
    image-space conditioning.} For Cosmos and Vista, latent-space fine-tuning achieves safety
    performance comparable to image-space fine-tuning, while the WMs retain
    the ability to decode interpretable visual forecasts.
    \item \textbf{World modeling helps most in lead-vehicle interactions,
    merging, and braking.}
    We use an AI agent (GPT-5.5) to automatically categorize model
    disagreements by primary interaction and motion pattern.
    Lead-vehicle interactions
    and lane changes/merges yield the largest net gains. After normalizing
    by category disagreement counts, lead-vehicle interactions and
    braking/stopping rank highest among identified interactions and motion
    patterns, respectively.
\end{itemize}

\section{Related Work}

\noindent\textbf{Traffic accident anticipation.}
Accident anticipation predicts hazards from observations preceding an event.
Early methods combine recurrent modeling with object
attention~\cite{chan2017anticipating} and adaptive early-prediction
losses~\cite{suzuki2018anticipating}. DADA-2000 links accident prediction to
driver attention~\cite{fang2019dada}, while DoTA provides temporal, spatial,
and categorical anomaly annotations~\cite{yao2020dota}.
WM-generated scenes further augment anticipation training~\cite{guan2025scene}.

\noindent\textbf{VLMs for safety anticipation.}
Language models connect risk prediction to semantic explanations and
driver-facing warnings.
Liao et al.~\cite{liao2024when} combine anticipation, localization, and
language alerts; LATTE~\cite{zhang2025latte} generates verbal hazard warnings.
BADAS-Reason~\cite{goldshmidt2026badas2} uses collision-prediction evidence
to produce driver actions and structured explanations, while
VLAlert~\cite{wang2026vlalert} learns when to remain silent, gather
observations, or issue an alert.


\noindent\textbf{WM--VLM integration.}
Recent systems link language reasoning with learned dynamics.
V-JEPA2~\cite{assran2025v} aligns its video encoder with
a language model for video question answering.
WorldVLM~\cite{englmeier2026worldvlm} conditions a driving WM on VLM behavior
commands. LCDrive~\cite{tan2025latentcot} interleaves action proposals with
latent WM tokens; DriveWorld-VLA~\cite{jia2026driveworldvla} couples latent
world modeling with vision--language--action planning.
LSRE~\cite{cheng2025lsre} learns latent risk boundaries in a recurrent WM
from VLM supervision. Our latent-token interface supplies predictive WM
features for pre-event VLM safety assessment. We measure their contribution
with history-only baselines across nine pairings, RGB/latent comparisons,
and unseen-dataset evaluation.

Complementary work studies predictive-policy enhancement and VLA/robotic
behavior modeling, including predictive WM policy improvement, control-oriented
latent representations, scene-graph atomic skills, unified fast-slow VLA
reasoning, action-aligned VLA geometry, variance-reduced policy evaluation,
and diffusion-policy correction~\cite{qi2025strengthening,qi2026gpc,qi2025control,qi2026compose,huang2025motvla,qi2026actionaligned,luo2026x4val,qi2026negativeguidance}.

\section{Method}
\label{sec:method}

\subsection{Problem Formulation}
\label{sec:method_problem}

We predict safety from observed history
$\mathcal{X}^{\mathrm{hist}}=\{x_t\mid\tau_t<\tau_{\mathrm{cut}}\}$,
where $x_t$ is the frame at timestamp $\tau_t$ and
$\tau_{\mathrm{cut}}=\tau_{\mathrm{event}}-1.5\,\mathrm{s}$ precedes the
annotated event time $\tau_{\mathrm{event}}$. The primary task is
\begin{equation}
    p(y\mid\mathcal{X}^{\mathrm{hist}}),
    \qquad y\in\{0,1\},
    \label{eq:primary_task}
\end{equation}
where safe ($y=0$) denotes nominal driving and unsafe ($y=1$) includes
collisions and near-misses; safe clips supply event-free comparison windows.
The predictor receives no ground-truth frames at or after the cutoff or
future trajectories; WM predictions use only history. A three-class
extension distinguishes safe, near-miss (hazardous interaction without
contact), and collision (physical contact) outcomes
(Appendix Fig.~\ref{fig:multilevel-safety-examples}). A separate extension
supplies ego meta-action annotations (Sec.~\ref{sec:method_meta_action}).

\subsection{History-Only VLM Baseline}
\label{sec:method_vlm}

The baseline estimates Eq.~\eqref{eq:primary_task} from the historical frames. Our primary VLM is Qwen3-2B~\cite{bai2025qwen3}.
Qwen3.5-0.8B and Qwen3.5-4B~\cite{qwen2026qwen35} vary both model family
and capacity. A fixed safety question elicits \texttt{yes} for safe and
\texttt{no} for unsafe.

Let $w_j$ be the $j$-th text token and $w_{<j}$ its prefix in the
prompt--answer sequence. With $\mathcal{A}$ the assistant's ground-truth
answer positions, training minimizes
\begin{equation}
    \mathcal{L}_{\mathrm{cls}}
    =-\frac{1}{|\mathcal{A}|}
    \sum_{j\in\mathcal{A}}
    \log p_{\theta}(w_j\mid w_{<j},\mathcal{X}^{\mathrm{hist}}),
    \label{eq:classification_loss}
\end{equation}
averaged over $|\mathcal{A}|$ answer tokens. The prompt and frames provide
context but are not prediction targets. We predict unsafe when the next-token
logit difference $s_{\mathrm{unsafe}}=\ell(\texttt{no})-\ell(\texttt{yes})$
is positive.

\subsection{Predictive WM Features}
\label{sec:method_wm_vlm}

\begin{figure*}[!tbp]
  \centering
  \includegraphics[width=\textwidth]{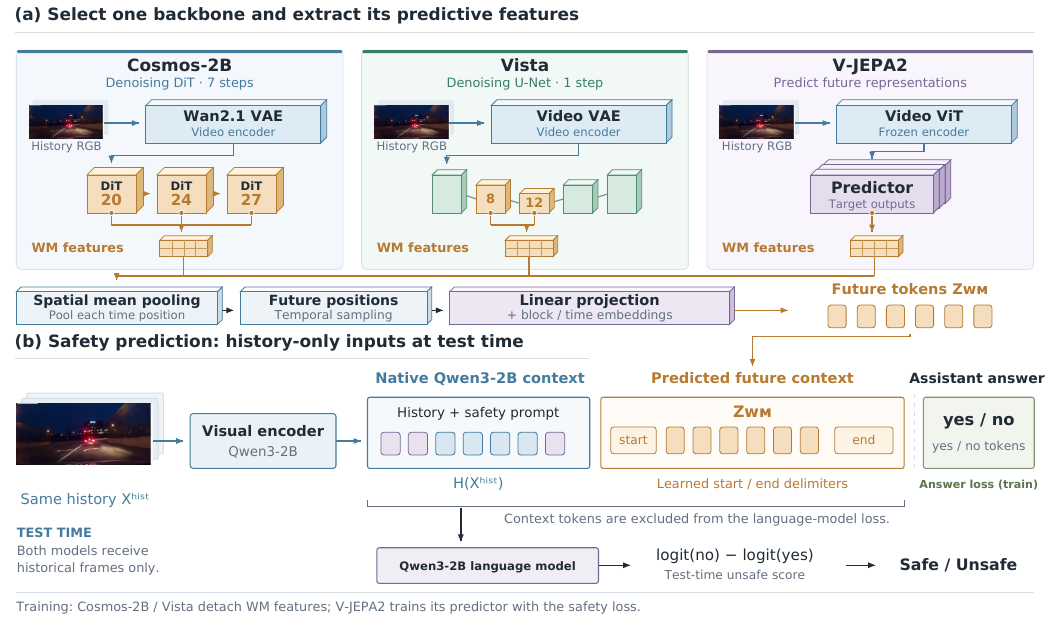}
  \caption{\textbf{Predictive features, shared token fusion.}
  (a) One selected WM supplies features for pooling, sampling, and projection.
  (b) Qwen3-2B receives observed history and predictive tokens; only answers
  incur language-model loss. Cosmos-2B/Vista detach features and retain
  generative objectives; V-JEPA2 freezes its encoder and trains its predictor
  through safety loss. Thumbnails are recorded; token counts and volume
  depths are schematic.}
  \label{fig:future_tokens_method}
\end{figure*}

We condition the VLM on WM features $G_{\phi}(\mathcal{X}^{\mathrm{hist}})$:
\begin{equation}
    p_{\theta}\!\left(
        y\mid\mathcal{X}^{\mathrm{hist}},
        G_{\phi}(\mathcal{X}^{\mathrm{hist}})
    \right).
    \label{eq:wm_vlm_task}
\end{equation}
Cosmos and Vista supply video-prediction hidden states; V-JEPA2 supplies
predicted latent tokens. These encode possible scene evolution (for
example, an approaching vehicle entering the ego vehicle's path) to
complement VLM scene semantics. Both branches use pre-event history with
backbone-specific sampling and preprocessing. Figure~\ref{fig:future_tokens_method}
shows the three alternative backbones and shared readout.

\noindent\textbf{Backbones.}
Cosmos-2B~\cite{nvidia2025worldsimulation} uses a Wan2.1 video autoencoder
and 28-block denoising diffusion Transformer (DiT). A separate feature pass
after seven Euler denoising steps reads blocks 20, 24, and 27, combining
late intermediate and final-block refinement features.
Vista~\cite{gao2024vista} uses a video autoencoder and denoising U-Net.
After one predictive denoising step, input block 8 and middle block 12
provide finer spatial and coarser bottleneck features, respectively.
V-JEPA2 ViT-L~\cite{assran2025v} predicts target-position latents from a
temporal prefix with context fraction $0.5$, entirely within the observed
window. Each retains its native
prediction procedure; the latent-token routes avoid RGB decoding.
Appendix~\ref{sec:implementation_backbones} gives checkpoints and sampling
settings.

\noindent\textbf{WM-only baselines.}
Compact readouts probe WM features without a VLM. Cosmos-2B and V-JEPA2
use learned-query attentive pooling to summarize spatiotemporal tokens,
followed by an MLP. Vista spatially pools its per-frame U-Net features and
uses a two-layer causal temporal Transformer to aggregate them over time
(Appendix~\ref{sec:implementation_heads}).

\subsection{Latent-Token Fusion and Training}
\label{sec:method_fusion}

We jointly fine-tune the WM and VLM, with the adapter and VLM minimizing
answer-token cross-entropy $\mathcal{L}_{\mathrm{cls}}$
(Eq.~\eqref{eq:classification_loss}). Cosmos-2B and Vista optimize
$\mathcal{L}_{\mathrm{WM}}+0.1\mathcal{L}_{\mathrm{cls}}$, using rectified-flow
velocity and diffusion losses, respectively. A separate history-conditioned
predictive pass supplies detached safety features: classification updates
only the adapter and VLM, while $\mathcal{L}_{\mathrm{WM}}$ trains the WM
with video-prediction targets.
Ground-truth futures never enter the safety context. For V-JEPA2, the
encoder is frozen and $\mathcal{L}_{\mathrm{cls}}$ trains the predictor,
adapter, and VLM, with no separate JEPA loss. Figure~\ref{fig:future_tokens_method}
shows these gradient routes.

\noindent\textbf{Predictive token construction.}
Let $\mathbf{F}^{(l)}\in\mathbb{R}^{T_l\times S_l\times D_l}$ denote block
$l$'s features, with temporal, spatial, and channel dimensions $T_l$, $S_l$,
and $D_l$. We spatially pool
$\mathbf{u}^{(l)}_t=S_l^{-1}\sum_{s=1}^{S_l}\mathbf{F}^{(l)}_{t,s}$,
retain predicted positions, and uniformly subsample to the budgets in
Appendix Table~\ref{tab:implementation_backbones}. V-JEPA2 already outputs
target positions. A learned projection maps features to VLM embeddings:
\begin{equation}
    \mathbf{z}^{(l)}_t
    =W_{\mathrm{proj}}\mathbf{u}^{(l)}_t
     +\mathbf{e}^{\mathrm{block}}_l
     +\mathbf{e}^{\mathrm{time}}_t,
    \label{eq:feature_projection}
\end{equation}
where learned vectors $\mathbf{e}^{\mathrm{block}}_l$ and
$\mathbf{e}^{\mathrm{time}}_t$ identify the source block and sampled temporal
position, respectively, in the VLM's embedding space. Concatenating the
features gives $\mathbf{Z}_{\mathrm{WM}}$; the VLM receives
\begin{equation}
    \left[
        \mathbf{H}(\mathcal{X}^{\mathrm{hist}});
        \mathbf{e}_{\mathrm{start}};
        \mathbf{Z}_{\mathrm{WM}};
        \mathbf{e}_{\mathrm{end}}
    \right],
    \label{eq:fusion_sequence}
\end{equation}
where $\mathbf{H}$ contains the native visual context and safety prompt,
and learned delimiters $\mathbf{e}_{\mathrm{start}}$ and
$\mathbf{e}_{\mathrm{end}}$ bound predictive tokens. 

\subsection{Meta-Action-Conditioned Extension}
\label{sec:method_meta_action}

We separately evaluate $p(y\mid\mathcal{X}^{\mathrm{hist}},m)$ with supplied
clip-level ego annotation $m$, training one model for each family: lane
context, lateral steering, or longitudinal motion. The VLM-only baseline
appends $m$ to its prompt. For Cosmos-2B + Qwen3-2B, adding $m$ to the WM
text condition gives tokens
$\mathbf{Z}_{\mathrm{WM}}=G_{\phi}(\mathcal{X}^{\mathrm{hist}},m)$
fused as in Eq.~\eqref{eq:fusion_sequence}
(Appendix Fig.~\ref{fig:04_context_and_supervision}). Safety labels and the
classification objective are unchanged.

\section{Experiments}
\label{sec:results}

\begin{table}[t]
    \centering
    \caption{Safety prediction on Nexar using all 25,967 validation clips.
    API references are zero-shot; other models are fine-tuned.
    Safety Head denotes a WM-only classifier. Unsafe is the positive class.
    API input protocols are detailed in Appendix~\ref{sec:api_protocol}.}
    \label{tab:vlm_results}
    \label{tab:api_references}
    \small
    \renewcommand{\arraystretch}{1.12}
    \setlength{\tabcolsep}{2.5pt}
    \begin{tabular*}{\columnwidth}{@{\extracolsep{\fill}}lcccc@{}}
    \toprule
    \textbf{Method} & \textbf{P} & \textbf{R} & \textbf{F1} & \textbf{Acc.} \\
    \midrule
    \multicolumn{5}{@{}l}{\textbf{Zero-shot API}} \\
    GPT-5.5                     & 0.279          & 0.127          & 0.175          & 0.879 \\
    GPT-6-Astra                  & 0.309          & 0.449          & 0.366          & 0.843 \\
    Claude-Opus-5.5              & 0.127          & 0.945          & 0.224          & 0.339 \\
    Gemini-3.1-Pro-Preview       & 0.175          & 0.485          & 0.257          & 0.717 \\
    Grok-4.7                    & 0.208          & 0.254          & 0.229          & 0.827 \\
    Kimi-K2.5                   & 0.208          & 0.324          & 0.253          & 0.807 \\
    \midrule
    \multicolumn{5}{@{}l}{\textbf{Fine-tuned VLMs}} \\
    Qwen3.5-0.8B                  & 0.899          & 0.629          & 0.740          & 0.955 \\
    Qwen3-2B                    & 0.546          & 0.942          & 0.691          & 0.915 \\
    Qwen3.5-4B                    & 0.591          & 0.530          & 0.559          & 0.915 \\
    \midrule
    \multicolumn{5}{@{}l}{\textbf{WM-only safety heads}} \\
    Cosmos-2B + Safety Head     & 0.366          & \textbf{0.954} & 0.529          & 0.828 \\
    Vista + Safety Head         & 0.365          & 0.940          & 0.526          & 0.829 \\
    V-JEPA2 + Safety Head        & 0.313          & 0.919          & 0.467          & 0.788 \\
    \midrule
    \multicolumn{5}{@{}l}{\textbf{WM--VLM fusion}} \\
    Cosmos-2B + Qwen3.5-0.8B           & 0.856          & 0.771          & \textbf{0.811} & 0.964 \\
    Cosmos-2B + Qwen3-2B             & 0.739          & 0.867          & 0.798          & 0.956 \\
    Cosmos-2B + Qwen3.5-4B             & \textbf{0.937} & 0.696          & 0.799          & \textbf{0.965} \\
    Vista + Qwen3.5-0.8B            & 0.792          & 0.792          & 0.792          & 0.958 \\
    Vista + Qwen3-2B              & 0.764          & 0.835          & 0.798          & 0.957 \\
    Vista + Qwen3.5-4B              & 0.907          & 0.689          & 0.783          & 0.961 \\
    V-JEPA2 + Qwen3.5-0.8B           & 0.869          & 0.742          & 0.801          & 0.963 \\
    V-JEPA2 + Qwen3-2B             & 0.790          & 0.824          & 0.807          & 0.960 \\
    V-JEPA2 + Qwen3.5-4B             & 0.936          & 0.701          & 0.802          & \textbf{0.965} \\
    \bottomrule
    \end{tabular*}
\end{table}

\begin{table}[!tb]
    \centering
    \caption{Zero-shot evaluation without target-dataset fine-tuning.}
    \label{tab:zero_shot_validation_results}
    \small
    \renewcommand{\arraystretch}{1.12}
    \setlength{\tabcolsep}{2.5pt}
    \begin{tabular*}{\columnwidth}{@{\extracolsep{\fill}}lcccc@{}}
    \toprule
    \textbf{Method} & \textbf{P} & \textbf{R} & \textbf{F1} & \textbf{Acc.} \\
    \midrule
    \multicolumn{5}{@{}l}{\textbf{Waymo (balanced subset)}} \\
    Qwen3-2B         & 0.600          & 0.563          & 0.581          & 0.594 \\
    Cosmos-2B + Qwen3-2B  & 0.667          & \textbf{0.813} & \textbf{0.732} & \textbf{0.703} \\
    Vista + Qwen3-2B   & 0.714          & 0.469          & 0.566          & 0.641 \\
    V-JEPA2 + Qwen3-2B  & \textbf{0.750} & 0.094          & 0.167          & 0.531 \\
    \midrule
    \multicolumn{5}{@{}l}{\textbf{DADA-2000}} \\
    Qwen3-2B         & 0.509          & 0.944          & 0.661          & 0.517 \\
    Cosmos-2B + Qwen3-2B  & 0.521          & \textbf{0.973} & \textbf{0.678} & \textbf{0.531} \\
    Vista + Qwen3-2B   & \textbf{0.522} & 0.737          & 0.611          & \textbf{0.531} \\
    V-JEPA2 + Qwen3-2B  & 0.511          & 0.764          & 0.612          & 0.516 \\
    \midrule
    \multicolumn{5}{@{}l}{\textbf{DoTA}} \\
    Qwen3-2B         & 0.700          & 0.952          & 0.806          & 0.682 \\
    Cosmos-2B + Qwen3-2B  & 0.698          & \textbf{0.970} & \textbf{0.812} & \textbf{0.687} \\
    Vista + Qwen3-2B   & \textbf{0.708} & 0.807          & 0.754          & 0.635 \\
    V-JEPA2 + Qwen3-2B  & 0.706          & 0.845          & 0.769          & 0.647 \\
    \bottomrule
    \end{tabular*}
\end{table}

\begin{table*}[!tb]
    \centering
    \caption{Training and evaluation protocols for WM--VLM interfaces.
    Each row specifies the training regime, the interface used during
    training, and the future input supplied at evaluation. Decoded RGB denotes
    predicted future images; tokens denote predicted latent features.
    All settings retain observed history.}
    \label{tab:representation_interface_results}
    \small
    \renewcommand{\arraystretch}{1.15}
    \setlength{\tabcolsep}{2.5pt}
    \begin{tabular*}{\textwidth}{@{\extracolsep{\fill}}lllrrrrrrrr@{}}
    \toprule
    \multicolumn{2}{c}{\textbf{Training}} &
    \multirow{2}{*}{\shortstack{\textbf{Evaluation}\\\textbf{future input}}} &
    \multicolumn{4}{c}{\textbf{Cosmos-2B + Qwen3-2B}} &
    \multicolumn{4}{c}{\textbf{Vista + Qwen3-2B}} \\
    \cmidrule(lr){1-2}\cmidrule(lr){4-7}\cmidrule(lr){8-11}
    \textbf{Regime} & \textbf{Interface} & &
    \textbf{P} & \textbf{R} & \textbf{F1} & \textbf{Acc.} &
    \textbf{P} & \textbf{R} & \textbf{F1} & \textbf{Acc.} \\
    \midrule
    Separate pretraining & RGB & Decoded RGB & 32.28\% & 97.30\% & 48.48\% & 79.10\% & 10.16\% & \textbf{100.00\%} & 18.44\% & 10.62\% \\
    \midrule
    Joint fine-tuning & Decoded RGB & Decoded RGB & \textbf{81.31\%} & 79.86\% & \textbf{80.58\%} & \textbf{96.11\%} & 69.77\% & 83.74\% & 76.12\% & 94.69\% \\
    \midrule
    Joint fine-tuning & Latent tokens & Decoded RGB & 10.90\% & 54.78\% & 18.18\% & 49.23\% & 11.39\% & 99.92\% & 20.44\% & 21.40\% \\
    Joint fine-tuning & Latent tokens & Latent tokens & 73.90\% & 86.70\% & 79.80\% & 95.60\% & 76.40\% & 83.50\% & 79.80\% & 95.70\% \\
    Joint fine-tuning & Latent tokens & RGB + tokens & 53.98\% & 92.99\% & 68.31\% & 91.28\% & 35.66\% & \textbf{100.00\%} & 52.57\% & 81.76\% \\
    \bottomrule
    \end{tabular*}
\end{table*}


We organize our evaluation around six questions.
\textbf{Q1:} Do predictive features improve safety assessment across WM--VLM
pairings?
\textbf{Q2:} Do the gains transfer to unseen datasets?
\textbf{Q3:} Which traffic interactions benefit most from predictive features?
\textbf{Q4:} How do latent-token and decoded-RGB interfaces compare in
accuracy and training cost?
\textbf{Q5:} Do the gains extend to fine-grained safety classification?
\textbf{Q6:} Do predictive features remain useful when ego meta-action
annotations are supplied?

\subsection{Experimental Setup}
\label{sec:experimental_setup}

\paragraph{Datasets and protocol.}
For Q1 and Q2, we fine-tune models only on the internal, non-public Nexar
dataset, using 23,628 unsafe and 210,065 safe training clips. Q1 uses a
separate validation split of 25,967 clips. Zero-shot transfer
uses a balanced subset of the Waymo Open Dataset for End-to-End Driving
(WOD-E2E)~\cite{xu2026wode2e}, alongside DADA-2000~\cite{fang2019dada}
and DoTA~\cite{yao2020dota}, without target-dataset fine-tuning.
Because the Waymo pool contains substantially more safe than unsafe clips,
we randomly sample safe clips to match the number of unsafe clips. The primary
observation cutoff is $1.5$ seconds before the event
(Sec.~\ref{sec:method}); ego meta-action annotations are supplied only in Q6.

\paragraph{Models and baselines.}
We evaluate all nine pairings of Cosmos-2B, Vista, and V-JEPA2 with
Qwen3.5-0.8B, Qwen3-2B, and Qwen3.5-4B. Each fusion model is compared with
its matched VLM-only baseline. WM-only safety heads test the utility of
predictive features without a VLM. Subsequent safety comparisons use
Qwen3-2B for both the VLM-only baseline and all WM--VLM models.
Each WM retains its native feature extraction and optimization.
Appendix~\ref{sec:implementation_details} details the architectures and training.
Table~\ref{tab:vlm_results} also includes zero-shot API references;
Appendix~\ref{sec:api_protocol} details their input protocols.

\paragraph{Metrics.}
Binary classification metrics are precision (P), recall (R), F1, and accuracy (Acc.), with
unsafe as the positive class. Three-class classification metrics are accuracy, macro F1,
and per-class F1. Score differences are stated in percentage points (pp).

\subsection{Safety Prediction Across Models (Q1)}
\label{sec:results_main}

Predictive WM features consistently improve VLM safety assessment:
all nine pairings outperform their matched history-only baselines in both
F1 and accuracy (Table~\ref{tab:vlm_results}). Gains range from 5.2 to
24.3 pp in F1 and from 0.3 to 5.0 pp in accuracy. With Qwen3-2B, all three
WMs raise F1 from 69.1\% to 79.8--80.7\%, showing that the benefit spans
generative and representation-predictive backbones. The best F1, 81.1\%,
comes from Cosmos-2B + Qwen3.5-0.8B; larger VLMs do not uniformly perform
better across the tested model families. 

The controls also favor combining predictive features with a VLM readout.
WM-only heads detect most unsafe cases (91.9--95.4\% recall), but their
low precision (31.3--36.6\%) produces many false alarms. Fusion yields
higher F1 than every WM-only head. Relative to Qwen3-2B alone, all three
fusion models also raise precision while lowering recall. Their gains
therefore reflect more selective safety judgments, with significantly fewer false alarms.

All six API references are evaluated on the full validation set.
GPT-6-Astra reaches the highest API F1 (36.6\%), with 44.9\% recall
(Table~\ref{tab:vlm_results}).

\subsection{Generalization to Unseen Datasets (Q2)}
\label{sec:results_transfer}
In this section, we test whether the benefits can extend beyond Nexar, since consistent in-domain gains do
not guarantee transfer (Table~\ref{tab:zero_shot_validation_results}).
Without target-dataset fine-tuning, Cosmos-2B + Qwen3-2B improves both F1
and accuracy over Qwen3-2B alone on all three unseen datasets, while Vista + Qwen3-2B and V-JEPA2 +
Qwen3-2B are not as good as Cosmos-2B + Qwen3-2B. The intuition about the advantage of Cosmos-2B for generalization may come from the broad dataset this world model is pre-trained on. The WM backbone
therefore matters for generalization, reflecting the broader challenge of
distribution shift in learned decision-making~\cite{qi2022invariant,zhang2026beacon}.

\subsection{Where Predictive Features Help (Q3)}
\label{sec:results_disagreements}

\begin{figure*}[!tbp]
    \centering
    \includegraphics[width=\textwidth]{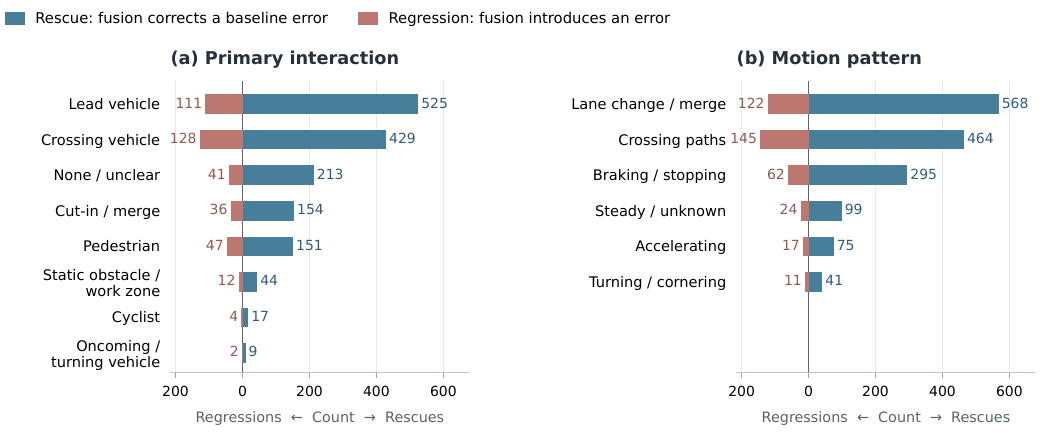}
    \caption{\textbf{Where predictive features help.} Rescues and regressions of
    Cosmos-2B + Qwen3-2B relative to Qwen3-2B on Nexar validation, grouped by
    (a) primary interaction and (b) motion pattern. Each panel covers the same
    1,923 disagreement samples. Bars show counts rather than category error
    rates; the overall net gain is 1,161 correct predictions.}
    \label{fig:disagreement-analysis}
\end{figure*}

We compare
Cosmos-2B + Qwen3-2B with Qwen3-2B on the Nexar evaluation clips. The models
disagree on 1,923 clips (Fig.~\ref{fig:disagreement-analysis}). Fusion
corrects 1,542 baseline errors (\emph{rescues}) and introduces 381 new
errors (\emph{regressions}), for a net gain of 1,161 correct predictions.

We group disagreements by interaction and motion using automated visual
labels. For each category, \emph{rescue share} is the fraction of
disagreements in which fusion is correct.
Lead-vehicle interactions have the largest net gain ($+414$) and highest
rescue share (82.5\%) among identified interactions. For motion patterns,
lane changes/merges have the largest net gain ($+446$), with an 82.3\%
rescue share. Braking/stopping has a similar rescue share (82.6\%) and
233 net corrections. In each of these categories, fusion corrects more
than four baseline errors for every new error it introduces. Appendix~\ref{sec:disagreement_analysis} gives the evaluation
details, full counts, and examples.

\subsection{World-Model Interfaces (Q4)}
\label{sec:results_representation}

\begin{figure*}[!tbp]
  \centering
  \includegraphics[width=\textwidth]{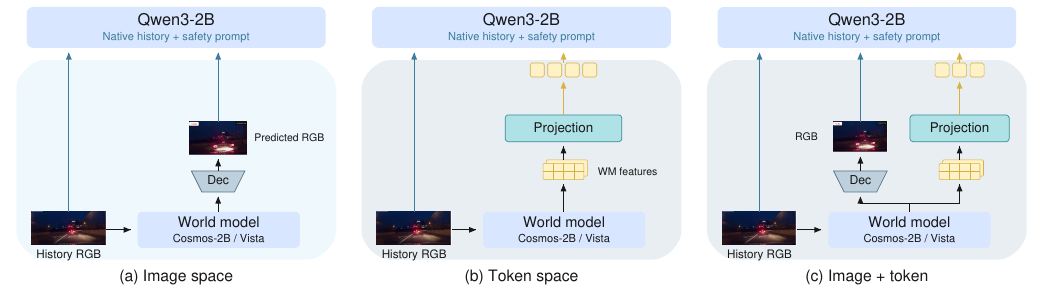}
  \caption{\textbf{Predictive interfaces:} (a) decoded RGB, (b) latent tokens,
  and (c) both. All retain observed history without ground-truth future inputs.
  RGB inputs pass through Qwen3-2B's native vision encoder, omitted for clarity.
  Training and evaluation interfaces are specified separately in
  Table~\ref{tab:representation_interface_results}. Dec denotes WM latent-to-RGB
  decoding. Image routes apply to Cosmos-2B/Vista; token counts are schematic.}
  \label{fig:02_interface_comparison}
\end{figure*}

\begin{figure*}[!tbp]
    \centering
    \includegraphics[width=0.85\linewidth]{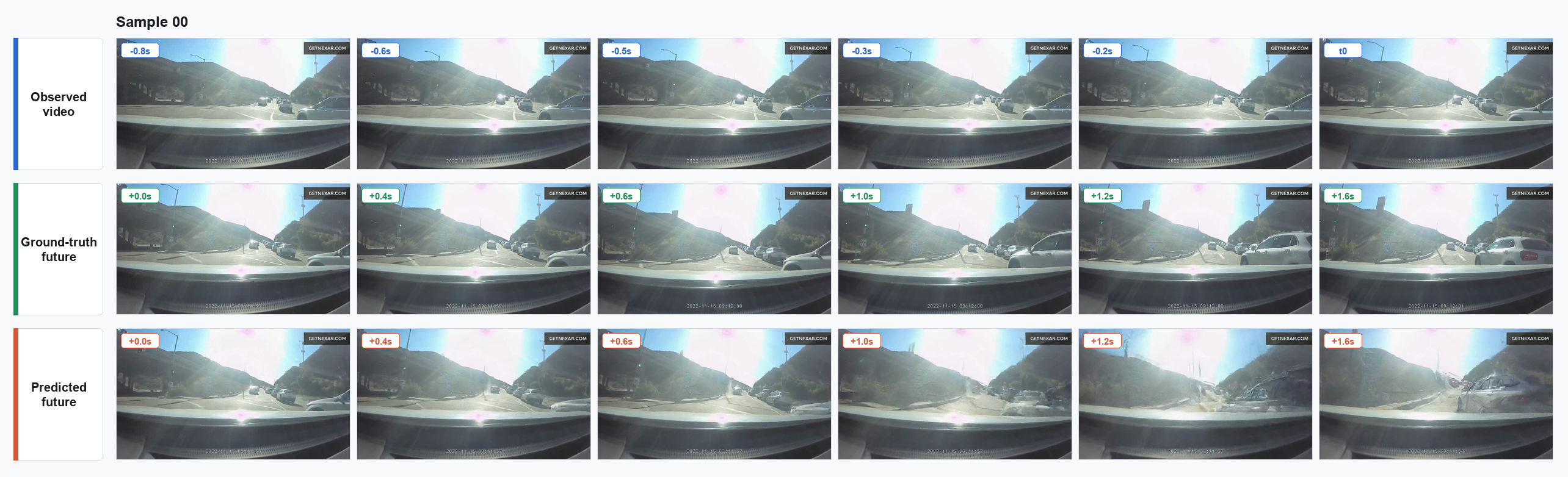}

    \vspace{0.5em}

    \includegraphics[width=0.85\linewidth]{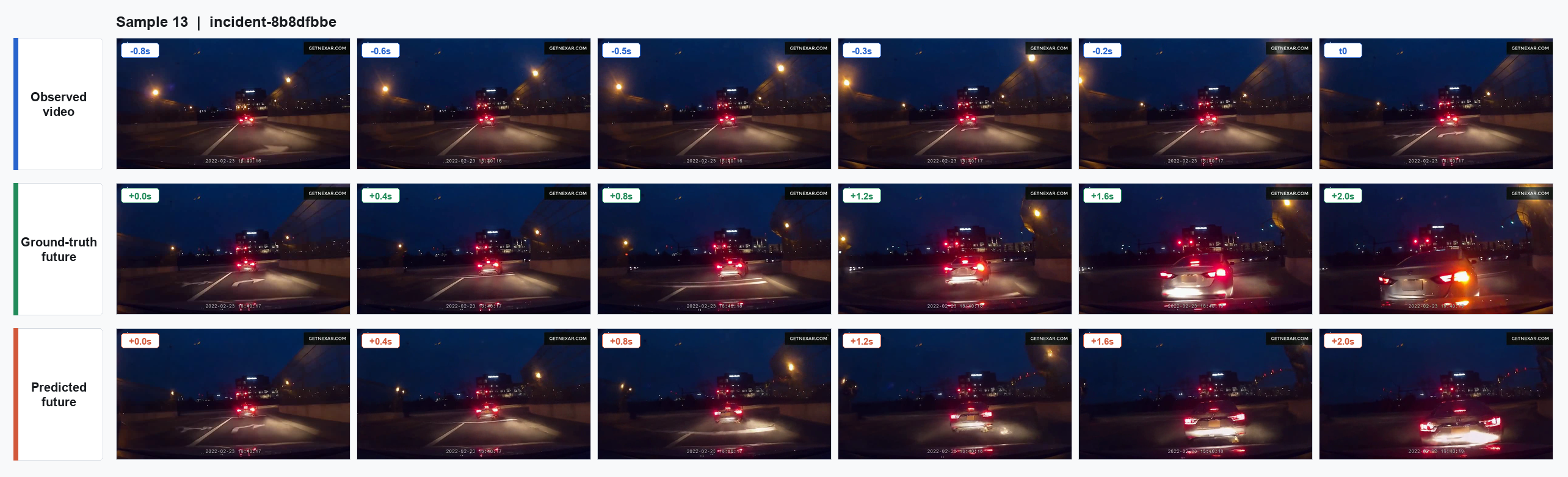}
    \caption{Qualitative future-prediction timelines for two validation scenes.
    Each example shows the observed history, the world-model prediction, and the
    realized future.}
    \label{fig:future_prediction_timelines}
\end{figure*}

Latent tokens provide an effective interface for WM predictions, with the
preferred interface depending on the backbone
(Table~\ref{tab:representation_interface_results};
Fig.~\ref{fig:02_interface_comparison}). When each interface is used for
both training and evaluation, Cosmos-2B + Qwen3-2B performs slightly better
with RGB: 80.58\% F1 and 96.11\% accuracy, versus 79.80\% and 95.60\% with
tokens. Vista + Qwen3-2B favors tokens, reaching 79.80\% F1 and 95.70\%
accuracy versus 76.12\% and 94.69\% with RGB. Tokens thus offer a competitive
alternative to decoded images across these two backbones.
Passing predictive latent features directly to the VLM also avoids future-frame
decoding, reducing the compute needed because decoding the latent features can be very expensive.

Historical runs also suggest lower training cost for the token route.
On 128 H100 GPUs (BF16/FSDP2, one sample per GPU), median step times are
7.68 seconds versus 10.36 seconds for Cosmos-2B and 5.34 seconds versus 9.32 seconds for
Vista (tokens versus RGB). Estimates use logged intervals from steps
5k--10k, excluding checkpoint and validation boundaries. 

Token-space end-to-end fine-tuning also preserves the ability to decode
visual forecasts (Fig.~\ref{fig:future_prediction_timelines}). These rollouts
make anticipated vehicle motion and changing proximity inspectable, providing
an interpretable view of the predicted scene dynamics while the VLM consumes
latent tokens.

Appendix~\ref{sec:evaluation_interface_sensitivity} details the
separate-pretraining baseline and evaluation-interface variations.

\subsection{Fine-Grained Safety Prediction (Q5)}
\label{sec:results_multiclass}

\begin{figure*}[!tbp]
    \centering
    \includegraphics[width=\textwidth]{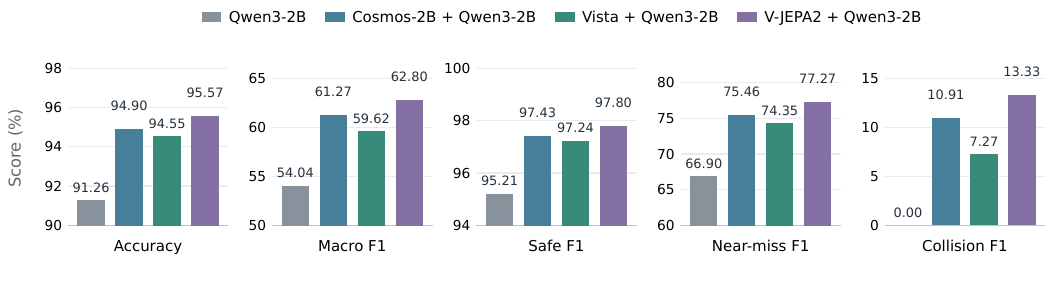}
    \caption{\textbf{Three-level safety prediction.}
    Each WM is fused with Qwen3-2B. Bar-chart panels compare accuracy, macro F1,
    and per-class F1. Y-axis ranges differ across panels; the first four start
    above zero. Labels above the bars give the exact percentage scores.}
    \label{fig:multiclass-results}
\end{figure*}

The benefit of prediction extends to finer safety distinctions, while
collision recognition remains difficult. Across safe, near-miss, and
collision outcomes, all three WM--VLM models improve accuracy, macro F1,
and every per-class F1 over Qwen3-2B alone
(Fig.~\ref{fig:multiclass-results}). V-JEPA2 + Qwen3-2B performs best,
reaching 95.57\% accuracy and 62.80\% macro F1, gains of 4.31 and 8.76 pp.
The larger per-class gains occur for unsafe outcomes, so the improvement
extends beyond recognizing nominal driving. Appendix
Fig.~\ref{fig:multilevel-safety-examples} illustrates the unsafe classes with
outcome frames withheld from the input.

\subsection{Conditioning on Ego Actions (Q6)}
\label{sec:results_extensions}

\begin{figure*}[!tbp]
    \centering
    \includegraphics[width=\textwidth]{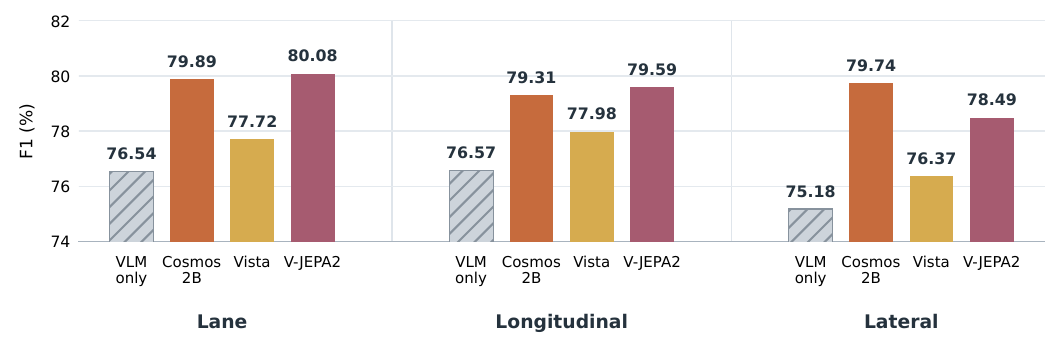}
    \caption{\textbf{Safety prediction with supplied ego meta-actions.}
    Bars show absolute F1 scores; gray hatched bars mark the Qwen3-2B baselines. All WMs are fused with Qwen3-2B. The shared y-axis
    starts at 74\%; labels give exact scores. Complete metrics are in
    Appendix Table~\ref{tab:meta_action_validation}.}
    \label{fig:meta-action-results}
\end{figure*}

Predictive features remain useful when safety assessment also receives
ego meta-action annotations. Across lane, longitudinal, and lateral
conditioning, all nine WM--VLM configurations improve F1 and accuracy over
their matched Qwen3-2B baselines, with F1 gains of 1.18--4.56 pp
(Fig.~\ref{fig:meta-action-results}). V-JEPA2 + Qwen3-2B leads for lane
(80.08\% F1) and longitudinal (79.59\%) conditioning, while Cosmos-2B +
Qwen3-2B leads for lateral conditioning (79.74\%). The common pattern is
higher precision and lower recall: fusion reduces false alarms while
missing some unsafe cases that the baseline detects. The benefit therefore
persists with additional clip-level context, alongside the same
precision--recall pattern seen in the history-only comparison. Complete
metrics appear in Appendix Table~\ref{tab:meta_action_validation}.

\FloatBarrier
\section{Conclusion}
\label{sec:conclusion}

World models can turn learned scene dynamics into useful evidence for
anticipatory safety reasoning. Across the tested model families, combining
predictive features with VLM scene understanding improves safety judgments
from pre-event observations. The benefits extend to finer safety
distinctions and supplied ego meta-actions, with the Cosmos-based model
also transferring to unseen datasets. For the generative WMs studied,
latent-space fine-tuning achieves safety performance comparable to
image-space conditioning while retaining interpretable visual forecasts.
Our analysis highlights lead-vehicle interactions, merging, and braking
as settings where prediction is particularly useful. World models therefore
help vision--language models anticipate driving risks by complementing
semantic scene understanding with learned predictions of what may happen
next.

\clearpage
\section*{LLM Usage Statement}

GPT-6.1-sol was used to assist with language polishing and manuscript
layout, as well as literature searches and proof-checking. GPT-5.5 was
used to annotate interactions and motion patterns for the disagreement
analysis. The authors take responsibility for the content and accuracy
of the final manuscript.

{
\small
\bibliographystyle{ieeenat_fullname}
\bibliography{main}

@inproceedings{suzuki2018anticipating,
  title={Anticipating traffic accidents with adaptive loss and large-scale incident {DB}},
  author={Suzuki, Tomoyuki and Kataoka, Hirokatsu and Aoki, Yoshimitsu and Satoh, Yutaka},
  booktitle={2018 IEEE/CVF Conference on Computer Vision and Pattern Recognition},
  pages={3521--3529},
  year={2018},
  organization={IEEE}
}

@inproceedings{fang2019dada,
  title={{DADA-2000}: Can driving accident be predicted by driver attention? Analyzed by a benchmark},
  author={Fang, Jianwu and Yan, Dingxin and Qiao, Jiahuan and Xue, Jianru and Wang, He and Li, Sen},
  booktitle={2019 IEEE Intelligent Transportation Systems Conference (ITSC)},
  pages={4303--4309},
  year={2019},
  organization={IEEE}
}

@inproceedings{xu2026wode2e,
  title={{WOD-E2E}: {Waymo Open Dataset} for End-to-End Driving in Challenging Long-tail Scenarios},
  author={Xu, Runsheng and Lin, Hubert and Jeon, Wonseok and Feng, Hao and Zou, Yuliang and Sun, Liting and Gorman, John and Tolstaya, Kate and Tang, Sarah and White, Brandyn and Sapp, Ben and Tan, Mingxing and Hwang, Jyh-Jing and Anguelov, Dragomir},
  booktitle={Proceedings of the IEEE/CVF Conference on Computer Vision and Pattern Recognition (CVPR)},
  pages={3709--3718},
  year={2026}
}

@inproceedings{sima2024drivelm,
  title={{DriveLM}: Driving with graph visual question answering},
  author={Sima, Chonghao and Renz, Katrin and Chitta, Kashyap and Chen, Li and Zhang, Hanxue and Xie, Chengen and Bei{\ss}wenger, Jens and Luo, Ping and Geiger, Andreas and Li, Hongyang},
  booktitle={European conference on computer vision},
  pages={256--274},
  year={2024},
  organization={Springer}
}

@article{tian2024drivevlm,
  title={{DriveVLM}: The convergence of autonomous driving and large vision-language models},
  author={Tian, Xiaoyu and Gu, Junru and Li, Bailin and Liu, Yicheng and Wang, Yang and Zhao, Zhiyong and Zhan, Kun and Jia, Peng and Lang, Xianpeng and Zhao, Hang},
  journal={arXiv preprint arXiv:2402.12289},
  year={2024}
}

@inproceedings{wang2024driving,
  title={Driving into the future: Multiview visual forecasting and planning with world model for autonomous driving},
  author={Wang, Yuqi and He, Jiawei and Fan, Lue and Li, Hongxin and Chen, Yuntao and Zhang, Zhaoxiang},
  booktitle={2024 IEEE/CVF Conference on Computer Vision and Pattern Recognition (CVPR)},
  pages={14749--14759},
  year={2024},
  organization={IEEE}
}

@inproceedings{min2024driveworld,
  title={{DriveWorld}: {4D} pre-trained scene understanding via world models for autonomous driving},
  author={Min, Chen and Zhao, Dawei and Xiao, Liang and Zhao, Jian and Xu, Xinli and Zhu, Zheng and Jin, Lei and Li, Jianshu and Guo, Yulan and Xing, Junliang and others},
  booktitle={2024 IEEE/CVF Conference on Computer Vision and Pattern Recognition (CVPR)},
  pages={15522--15533},
  year={2024},
  organization={IEEE}
}

@article{gao2024vista,
  title={{Vista}: A generalizable driving world model with high fidelity and versatile controllability},
  author={Gao, Shenyuan and Yang, Jiazhi and Chen, Li and Chitta, Kashyap and Qiu, Yihang and Geiger, Andreas and Zhang, Jun and Li, Hongyang},
  journal={Advances in Neural Information Processing Systems},
  volume={37},
  pages={91560--91596},
  year={2024}
}

@article{assran2025v,
  title={{V-JEPA 2}: Self-supervised video models enable understanding, prediction and planning},
  author={Assran, Mido and Bardes, Adrien and Fan, David and Garrido, Quentin and Howes, Russell and Muckley, Matthew and Rizvi, Ammar and Roberts, Claire and Sinha, Koustuv and Zholus, Artem and others},
  journal={arXiv preprint arXiv:2506.09985},
  year={2025}
}

@article{bai2025qwen3,
  title={{Qwen3-VL} technical report},
  author={Bai, Shuai and Cai, Yuxuan and Chen, Ruizhe and Chen, Keqin and Chen, Xionghui and Cheng, Zesen and Deng, Lianghao and Ding, Wei and Gao, Chang and Ge, Chunjiang and others},
  journal={arXiv preprint arXiv:2511.21631},
  year={2025}
}

@article{nvidia2025worldsimulation,
  title={{World Simulation with Video Foundation Models for Physical AI}},
  author={{NVIDIA} and others},
  journal={arXiv preprint arXiv:2511.00062},
  year={2025}
}

@article{yao2020dota,
  title={{When, Where, and What? A New Dataset for Anomaly Detection in Driving Videos}},
  author={Yao, Yu and Wang, Xizi and Xu, Mingze and Pu, Zelin and Atkins, Ella and Crandall, David},
  journal={arXiv preprint arXiv:2004.03044},
  year={2020}
}

@misc{qwen2026qwen35,
  title={{Qwen3.5}},
  author={{Qwen Team}},
  year={2026},
  howpublished={\url{https://huggingface.co/Qwen/Qwen3.5-0.8B}},
  note={Official model card}
}

@article{moura2025nexar,
  title={{Nexar Dashcam Collision Prediction Dataset and Challenge}},
  author={Moura, Daniel C. and Zhu, Shizhan and Zvitia, Orly},
  journal={arXiv preprint arXiv:2503.03848},
  year={2025}
}

@article{goldshmidt2026badas2,
  title={{Beyond the Beep: Scalable Collision Anticipation and Real-Time Explainability with BADAS-2.0}},
  author={Goldshmidt, Roni and Scott, Hamish and Niccolini, Lorenzo and Matzner, Hernan},
  journal={arXiv preprint arXiv:2604.05767},
  year={2026}
}

@misc{endresen2025nexar,
  title={{Nexar Dashcam Kaggle Challenge}},
  author={Endresen, Paul},
  howpublished={\href{https://3lc.ai/nexar-dashcam-kaggle-challenge/}{3LC blog}},
  year={2025},
  url={https://3lc.ai/nexar-dashcam-kaggle-challenge/},
  note={Winner's write-up; reports a leaderboard score of 0.898. Accessed November 2, 2026}
}

@article{qi2026gpc,
  title={Inference-Time Enhancement of Generative Robot Policies via Predictive World Modeling},
  author={Qi, Han and Yin, Haocheng and Zhu, Aris and Du, Yilun and Yang, Heng},
  journal={IEEE Robotics and Automation Letters},
  volume={11},
  number={5},
  pages={5534--5541},
  year={2026},
  doi={10.1109/LRA.2026.3673995}
}

@article{qi2025strengthening,
  title={Strengthening Generative Robot Policies through Predictive World Modeling},
  author={Qi, Han and Yin, Haocheng and Du, Yilun and Yang, Heng},
  journal={arXiv preprint arXiv:2502.00622},
  year={2025}
}

@inproceedings{qi2022invariant,
  title={Data-Driven Offline Decision-Making via Invariant Representation Learning},
  author={Qi, Han and Su, Yi and Kumar, Aviral and Levine, Sergey},
  booktitle={Advances in Neural Information Processing Systems},
  volume={35},
  pages={13226--13237},
  year={2022}
}

@inproceedings{qi2025control,
  title={Control-oriented Clustering of Visual Latent Representation},
  author={Qi, Han and Yin, Haocheng and Yang, Heng},
  booktitle={International Conference on Learning Representations},
  year={2025}
}

@inproceedings{qi2026compose,
  title={Compose by Focus: Scene Graph-based Atomic Skills},
  author={Qi, Han and Chen, Changhe and Yang, Heng},
  booktitle={2026 IEEE International Conference on Robotics and Automation (ICRA)},
  year={2026},
  organization={IEEE}
}

@article{huang2025motvla,
  title={{MoTVLA}: A Vision-Language-Action Model with Unified Fast-Slow Reasoning},
  author={Huang, Wenhui and Chen, Changhe and Qi, Han and Lv, Chen and Du, Yilun and Yang, Heng},
  journal={arXiv preprint arXiv:2510.18337},
  year={2025}
}

@article{luo2026x4val,
  title={{X4Val}: Learning Neural Surrogates for Variance-Reduced Policy Evaluation},
  author={Luo, Rachel and Watson, Michael and Sharma, Apoorva and Yang, Heng and Qi, Han and Schmerling, Edward and Veer, Sushant and Ivanovic, Boris and Pavone, Marco},
  journal={arXiv preprint arXiv:2606.05159},
  year={2026}
}

@article{zhang2026beacon,
  title={{BEACON}: Cross-Domain Co-Training of Generative Robot Policies via Best-Effort Adaptation},
  author={Zhang, Antong and Qi, Han and Yang, Heng},
  journal={arXiv preprint arXiv:2605.08571},
  year={2026}
}

@article{qi2026actionaligned,
  title={Action-aligned Representation Geometry in Vision--Language--Action Models},
  author={Qi, Han and Su, Huangyuan and Shao, Liuyixin and Li, Na and Yang, Heng},
  journal={Research Square preprint},
  year={2026},
  doi={10.21203/rs.3.rs-10286824/v1}
}

@inproceedings{qi2026negativeguidance,
  title={Beyond Positive Bias: Customizing and Correcting Pretrained Diffusion Policies via Negative Guidance},
  author={Qi, Han and Li, Y and Shao, L and Yang, Heng and Held, D},
  booktitle={RSS 2026 Workshop on Diffusion for Robot Learning},
  year={2026}
}

@inproceedings{chan2017anticipating,
  title={Anticipating Accidents in Dashcam Videos},
  author={Chan, Fu-Hsiang and Chen, Yu-Ting and Xiang, Yu and Sun, Min},
  booktitle={Computer Vision -- ACCV 2016},
  pages={136--153},
  year={2017},
  publisher={Springer},
  doi={10.1007/978-3-319-54190-7_9}
}

@article{guan2025scene,
  title={World model-based end-to-end scene generation for accident anticipation in autonomous driving},
  author={Guan, Yanchen and Liao, Haicheng and Wang, Chengyue and Liu, Xingcheng and Zhang, Jiaxun and Li, Zhenning},
  journal={Communications Engineering},
  volume={4},
  pages={144},
  year={2025},
  doi={10.1038/s44172-025-00474-7}
}

@article{wang2026vlalert,
  title={Observe Before You Alert: Adaptive Driver Alerting with Vision-Language Models},
  author={Wang, Yuhang and Li, Lingyao and Zhou, Hao},
  journal={arXiv preprint arXiv:2609.08130},
  year={2026}
}

@inproceedings{englmeier2026worldvlm,
  title={{WorldVLM}: Combining World Model Forecasting and Vision-Language Reasoning},
  author={Englmeier, Stefan and Winter, Katharina and Flohr, Fabian B.},
  booktitle={2026 IEEE International Conference on Intelligent Transportation Systems (ITSC)},
  year={2026}
}

@inproceedings{liao2024when,
  title={When, Where, and What? A Benchmark for Accident Anticipation and Localization with Large Language Models},
  author={Liao, Haicheng and Li, Yongkang and Wang, Chengyue and Guan, Yanchen and Tam, Kahou and Tian, Chunlin and Li, Li and Xu, Chengzhong and Li, Zhenning},
  booktitle={Proceedings of the 32nd ACM International Conference on Multimedia},
  pages={8--17},
  year={2024},
  doi={10.1145/3664647.3681326}
}

@article{zhang2025latte,
  title={{LATTE}: A Real-time Lightweight Attention-based Traffic Accident Anticipation Engine},
  author={Zhang, Jiaxun and Guan, Yanchen and Wang, Chengyue and Liao, Haicheng and Zhang, Guohui and Li, Zhenning},
  journal={Information Fusion},
  volume={122},
  pages={103173},
  year={2025},
  doi={10.1016/j.inffus.2025.103173}
}

@article{tan2025latentcot,
  title={Latent Chain-of-Thought World Modeling for End-to-End Driving},
  author={Tan, Shuhan and Chitta, Kashyap and Chen, Yuxiao and Tian, Ran and You, Yurong and Wang, Yan and Luo, Wenjie and Cao, Yulong and Kr{\"a}henb{\"u}hl, Philipp and Pavone, Marco and Ivanovic, Boris},
  journal={arXiv preprint arXiv:2512.10226},
  year={2025}
}

@inproceedings{jia2026driveworldvla,
  title={{DriveWorld-VLA}: Unified Latent-Space World Modeling with Vision--Language--Action for Autonomous Driving},
  author={Jia, Feiyang and Liu, Lin and Song, Ziying and Jia, Caiyan and Ye, Hangjun and Hao, Xiaoshuai and Chen, Long},
  booktitle={Proceedings of the 43rd International Conference on Machine Learning},
  volume={306},
  series={Proceedings of Machine Learning Research},
  pages={51836--51856},
  year={2026},
  publisher={PMLR},
  url={https://proceedings.mlr.press/v306/jia26f.html}
}

@article{cheng2025lsre,
  title={{LSRE}: Latent Semantic Rule Encoding for Real-Time Semantic Risk Detection in Autonomous Driving},
  author={Cheng, Qian and Zhou, Weitao and Jing, Cheng and Deng, Nanshan and Wen, Junze and Liu, Zhaoyang and Jiang, Kun and Yang, Diange},
  journal={arXiv preprint arXiv:2512.24712},
  year={2025}
}
}

\clearpage
\appendix
\section{Implementation Details}
\label{sec:appendix}
\label{sec:implementation_details}

We describe the shared protocol and training recipes, followed by
experiment-specific settings. Appendices~\ref{sec:supplementary_implementation}
and~\ref{sec:supplementary_visualizations} provide additional experiments
and qualitative analysis, respectively.

\subsection{Data and Observation Protocol}
\label{sec:implementation_data}

All models in the Q1 and Q2 comparisons are fine-tuned on Nexar only.
We partition the internal Nexar clips into training and validation sets
with a 90:10 split within each safe and unsafe source, using seed 42.
The training partition contains 233,693 clips (210,065 safe and 23,628
unsafe); the validation partition contains 25,967 clips (23,341 safe and
2,626 unsafe). Collision and near-miss annotations define the unsafe
class. The safe source includes nominal driving and non-collision events
such as braking, cornering, and work-zone traversal. We sample the safe
and unsafe sources with equal probability during training; validation retains
the naturally imbalanced class distribution.

Video sampling uses a four-second window with an annotated temporal
anchor. The safety input ends 1.5 seconds before that anchor, following
Section~\ref{sec:method_problem}. Each backbone applies its own temporal
sampling and image preprocessing within the available history. The VLM
uses uniformly selected historical images and its native image processor.
For the generative WMs, the training window also supplies targets for the
WM objective. The safety readout uses a separate predictive pass
conditioned on history.

\subsection{Backbones and Latent-Token Interface}
\label{sec:implementation_backbones}

Table~\ref{tab:implementation_backbones} summarizes the backbones and
WM-feature interfaces used in the main model comparisons.
We initialize Cosmos-2B from \texttt{nvidia/Cosmos-Predict2.5-2B}, Vista
from \texttt{OpenDriveLab/Vista}, and V-JEPA2 from
\texttt{facebook/vjepa2-vitl-fpc64-256}. For the 0.8B, 2B, and 4B
comparisons, we initialize the VLM from \texttt{Qwen3.5-0.8B},
\texttt{Qwen3-VL-2B-Instruct}, and \texttt{Qwen3.5-4B}, respectively.
Each WM--VLM pairing has a separately trained
adapter whose output width matches the selected VLM's text embeddings.

\begin{table*}[t]
    \centering
    \caption{Backbone and WM-feature interface settings. Generative-WM
    sequence lengths include observed
    conditioning and prediction positions. V-JEPA2 resamples the available
    history to its 64-frame encoder input. Feature-token budgets are upper
    bounds after pooling and sampling, excluding two learned delimiters.}
    \label{tab:implementation_backbones}
    \small
    \renewcommand{\arraystretch}{1.15}
    \setlength{\tabcolsep}{4pt}
    \begin{tabular*}{\textwidth}{@{\extracolsep{\fill}}lccc@{}}
        \toprule
        Setting & Cosmos-2B & Vista & V-JEPA2 \\
        \midrule
        Predictive backbone & 28-block DiT & Video U-Net & ViT-L + predictor \\
        Feature width & 2,048 & 1,280 & 1,024 \\
        Feature source & Blocks 20, 24, 27 & Input block 8, middle block 12 & Predictor-derived latents \\
        Predictive denoising steps & 7 & 1 & --- \\
        Feature-token budget (0.8B / 2B / 4B) & 24 / 24 / 24 & 8 / 8 / 24 & 24 / 24 / 24 \\
        WM sequence length & 45 & 24 & 64 \\
        WM / predictor peak learning rate & $4.3\!\times\!10^{-5}$ & $5\!\times\!10^{-5}$ & $5\!\times\!10^{-5}$ \\
        WM / predictor weight decay & 0.001 & 0.01 & 0.01 \\
        \bottomrule
    \end{tabular*}
\end{table*}

Cosmos uses three conditioning positions in the temporally compressed
Wan2.1 video-autoencoder latent space. A dedicated feature pass after seven
Euler denoising steps reads blocks 20, 24, and 27 of its 28-block DiT,
combining late intermediate and final-block refinement features.
Vista uses a video autoencoder and denoising U-Net, conditions on the first
three sampled images, and extracts features after one predictive denoising
step. Input block 8 provides finer spatial features and middle block 12
provides coarser bottleneck features, giving complementary spatial scales.
All three WMs receive only historical frames. V-JEPA2 resizes and
normalizes this history to its native $64$-frame, $256\times256$ input;
its classification-adapted predictor provides latent representations
within that history. Cosmos and Vista supply post-cutoff video forecasts.
For history-only prediction, Cosmos uses a fixed text prompt and Vista's
action controls are disabled.

The adapter consists of one affine projection, learned source-block and
temporal embeddings, and two learned delimiter embeddings. We spatially
average features at each temporal position, retain prediction positions,
and uniformly subsample when they exceed the token budget.
For multiple feature blocks, the total budget is divided across the
blocks; shorter sequences retain all available tokens. The
projected tokens are inserted before the assistant answer and participate
in the VLM's causal attention, with their language-model targets masked.

\subsection{Optimization and Safety Scoring}
\label{sec:implementation_optimization}

We train the fine-tuned models in Table~\ref{tab:vlm_results} for
10,000 optimizer updates
with seed 42, BF16 mixed precision, gradient clipping at norm 1.0, and
one sample per GPU without gradient accumulation, using 128 H100 GPUs. Fusion models
use fully sharded data parallelism (FSDP2). We use AdamW with
$\beta_1=0.9$ and $\beta_2=0.999$. The VLM peak learning rate is
$2\times10^{-5}$ and the fusion-adapter rate is $10^{-4}$.
Vista uses a tenfold smaller learning rate for spatial than temporal
U-Net parameters. Learning rates warm up linearly over 200 updates;
the VLM-only, Cosmos, and Vista recipes then use linear decay toward
0.1 of the peak rate over a 10,000-step decay interval, while V-JEPA2
fusion retains the peak rate after warmup.

We fully fine-tune the VLM. Cosmos and Vista also fine-tune their
denoisers while keeping their video autoencoders frozen. Their
generative and classification branches follow the gradient separation
in Section~\ref{sec:method_fusion}: the safety loss trains the adapter
and VLM, and the WM loss trains the denoiser. V-JEPA2 keeps its encoder
frozen and trains its predictor and readout with the safety loss.

The binary user question is: ``Based on the driving history shown in
these frames, will the future driving scenario be safe? Answer yes or
no.'' The targets are \texttt{yes} for safe and \texttt{no} for unsafe.
Only assistant-answer positions receive classification supervision.
At inference, we compare the two answer-token logits, equivalent to a 0.5
threshold after a two-token softmax. For the fine-tuned models,
Table~\ref{tab:vlm_results} reports validation metrics at the final update.

\subsection{WM-Only Safety Heads}
\label{sec:implementation_heads}

The WM-only controls retain their respective predictive backbones and
replace the VLM with a binary classifier. Cosmos and V-JEPA2 use 12
learned attention queries. Each query aggregates spatiotemporal
features, which are projected to 64 dimensions and concatenated into
a 768-dimensional representation. A three-layer MLP with hidden width
768, layer normalization, GELU activations, and dropout 0.1 produces
one safety logit. Cosmos pools across all three tapped DiT blocks;
V-JEPA2 pools the predictor's target tokens.

Vista spatially averages each feature map, concatenates the two tapped
blocks at each frame, and projects to width 256. A two-layer causal
Transformer with four attention heads, feed-forward width 1,024,
learned temporal embeddings, and dropout 0.1 classifies from the final
temporal position. All three heads use binary cross-entropy on the
unsafe logit. Cosmos and Vista train their heads at $10^{-4}$ alongside
the WM objective, with the classification term weighted by 0.1;
V-JEPA2 trains its predictor and head with classification loss at
$5\times10^{-5}$.

\subsection{World-Model Interface Comparison}
\label{sec:implementation_interfaces}

Table~\ref{tab:representation_interface_results} pairs Cosmos-2B or Vista
with Qwen3-VL-2B. The separate-pretraining control loads WM and history-only
VLM checkpoints independently, then appends decoded future images to history
at evaluation without joint adaptation.

For joint RGB fine-tuning, each WM produces one future per clip;
its frozen video autoencoder decodes the
prediction, and history plus predicted images enter the VLM through its
native vision encoder. The combined sequence is uniformly sampled to at
most eight images, and no latent feature tokens are injected. Both RGB runs
train for 10,000 updates with
$\mathcal{L}_{\mathrm{WM}}+0.1\mathcal{L}_{\mathrm{cls}}$, using the
optimizer and gradient routing in Appendix~\ref{sec:implementation_optimization}.

Latent-token training follows the 2B adapter settings in
Table~\ref{tab:implementation_backbones}. We reuse each
token-trained checkpoint for three evaluation routes: predicted tokens,
decoded RGB, or both, without additional fine-tuning. All routes retain
observed history and use the same binary answer-token scoring rule.

\subsection{Three-Level Safety Classification}
\label{sec:implementation_multiclass}

All four models in Section~\ref{sec:results_multiclass} use Qwen3-2B and
train for 10,000 updates (seed 42), following the history-only Nexar
protocol in Appendix~\ref{sec:implementation_data}.
Safe clips have class ID 0; a shared clip-level severity
annotation file maps unsafe clips to near-miss (1) or collision (2).
The training prompt represents safe, near-miss, and collision with the
answer strings \texttt{safe}, \texttt{minor unsafe}, and \texttt{very unsafe},
respectively. Autoregressive cross-entropy supervises the complete assistant answer
as in Eq.~\eqref{eq:classification_loss}. WM feature extraction, token
fusion, and gradient routing follow the 2B settings above. Inference selects
the answer with the largest first-token logit. Final-checkpoint evaluation
reports accuracy, per-class F1, and macro F1, the unweighted mean of the
three class F1 scores.

\subsection{Meta-Action Conditioning}
\label{sec:implementation_meta_action}

For the experiments in Section~\ref{sec:results_extensions}, we select
Nexar clips with meta-action annotations before the deterministic 90:10
split (seed 42).
Each run loads one field: lane context (e.g., \texttt{Keep Lane}),
longitudinal motion (\texttt{Maintain Speed}), or lateral steering
(\texttt{Steer Left}). Separate Qwen3-2B models are trained for each
annotation family. The VLM-only baseline inserts a short text statement
before the safety question, such as ``Lane context: Keep Lane.'' Cosmos
appends the action description to its WM text condition and encodes it
per sample. Feature taps and latent-token fusion follow the 2B settings
above. Binary safety targets and the assistant-answer loss are retained;
Table~\ref{tab:meta_action_validation} gives the complete metrics.

\section{Additional Experiments}
\label{sec:supplementary_implementation}

\subsection{Additional Interface Comparisons}
\label{sec:evaluation_interface_sensitivity}

\paragraph{Separate-pretraining baseline.}
To avoid joint image-space training, we fine-tune the WM and VLM
independently with their video-prediction and safety-classification
objectives, respectively. At evaluation, decoded WM predictions are
appended to the observed history and passed to the VLM without joint
adaptation. For both backbones, this baseline underperforms joint
fine-tuning through either the RGB or latent-token interface
(Table~\ref{tab:representation_interface_results}). All routes retain
observed history; joint fine-tuning follows the optimization in
Sec.~\ref{sec:method_fusion}.

\paragraph{Evaluation interface sensitivity.}
Table~\ref{tab:representation_interface_results} also evaluates token-trained
models with decoded RGB or RGB plus tokens, without additional fine-tuning.
Replacing tokens with RGB reduces F1 to 18.18\% for Cosmos-2B + Qwen3-2B
and 20.44\% for Vista + Qwen3-2B; adding RGB alongside tokens lowers F1
to 68.31\% and 52.57\%, respectively. These drops show that changing the
evaluation input can disrupt the trained readout. The matched-interface
comparisons in Sec.~\ref{sec:results_representation} evaluate RGB and tokens
with their respective training protocols.

\subsection{Nexar Collision Prediction Challenge}
\label{sec:nexar_challenge}

We additionally evaluate on the Nexar Dashcam Collision Prediction
Challenge~\cite{moura2025nexar}, which provides 1,500 training videos with
equal numbers of normal-driving and collision/near-miss examples.
Its 1,344 test clips comprise 667 public and 677 private clips; positive
clips end 0.5, 1.0, or 1.5 seconds before the event.

Starting from our internal-Nexar-trained checkpoints, we fine-tune the
VLM-only and Cosmos+VLM models on the same stratified split of 1,350
training and 150 validation videos (seed 42), partitioned before temporal
windowing. Both VLMs sample eight frames from the same nine-frame
historical prefix; Cosmos conditions on all nine images. We train each
model for 1,000 optimizer updates with a fresh optimizer, using eight
GPUs and one sample per GPU. Training samples positive prefixes at the
three lead times and negative windows from normal-driving videos.

At test time, each model observes the available prefix ending at the
clip's final frame and outputs one unsafe probability per video. The
official scorer computes AP for each lead-time group and reports their
unweighted mean, independently on the full, public, and
private test sets. Full-test mAP is recomputed over all clips rather
than averaged from the two subset scores.

Table~\ref{tab:nexar_challenge} reports single-checkpoint results at steps
600 and 700 for the VLM-only and fusion models, respectively.
Cosmos+VLM improves full-test mAP by 12.62 percentage points over the
matched VLM-only model. BADAS-2.0-Flash and the
reported original Kaggle winner provide external references with
different training data and regimes. Our scores use the released
official scorer offline and do not establish Kaggle leaderboard ranks.

\begin{table}[t]
    \centering
    \caption{Nexar collision prediction mAP. Our models use Qwen3-2B
    with eight observed VLM frames and one checkpoint each. BADAS-2.0-Flash is
    the best full-test variant reported in its paper. The original
    Kaggle winner's subset scores are rounded historical reports
    ($\approx$); dashes indicate unreported scores.}
    \label{tab:nexar_challenge}
    \small
    \renewcommand{\arraystretch}{1.12}
    \setlength{\tabcolsep}{2pt}
    \begin{tabular*}{\columnwidth}{@{\extracolsep{\fill}}lrrr@{}}
        \toprule
        Method & \shortstack{Full\\(1,344)} &
        \shortstack{Private\\(677)} & \shortstack{Public\\(667)} \\
        \midrule
        VLM only & 0.79459 & 0.78541 & 0.80503 \\
        Cosmos+VLM & 0.92082 & \textbf{0.93200} & \textbf{0.91084} \\
        \midrule
        BADAS-2.0-Flash~\cite{goldshmidt2026badas2} & \textbf{0.941} & --- & --- \\
        \shortstack[l]{Original Kaggle winner\\(reported)~\cite{endresen2025nexar}} &
        --- & $\approx$0.872 & $\approx$0.898 \\
        \bottomrule
    \end{tabular*}
\end{table}

\subsection{Meta-Action Conditioning}

Table~\ref{tab:meta_action_validation} gives the complete metrics for
Figure~\ref{fig:meta-action-results}, using the implementation in
Appendix~\ref{sec:implementation_meta_action}. Each action setting has
its own matched Qwen3-2B baseline; every WM row denotes fusion with Qwen3-2B.

\begin{table}[t]
    \centering
    \caption{Safety prediction conditioned on ego meta-actions. All WM rows
    use Qwen3-2B.}
    \label{tab:meta_action_validation}
    \normalsize
    \renewcommand{\arraystretch}{1.12}
    \setlength{\tabcolsep}{3.5pt}
    \begin{tabular*}{\columnwidth}{@{\extracolsep{\fill}}lcccc@{}}
    \toprule
    \textbf{Model} & \textbf{P} & \textbf{R} & \textbf{F1} & \textbf{Acc.} \\
    \midrule
    \multicolumn{5}{@{}l}{\textbf{Lane}} \\
    Qwen3-2B & 67.85\% & 87.77\% & 76.54\% & 90.08\% \\
    Cosmos-2B & 76.36\% & 83.76\% & 79.89\% & 92.24\% \\
    Vista & 70.71\% & 86.27\% & 77.72\% & 90.89\% \\
    V-JEPA2 & 80.22\% & 79.94\% & \textbf{80.08\%} & \textbf{92.68\%} \\
    \midrule
    \multicolumn{5}{@{}l}{\textbf{Longitudinal}} \\
    Qwen3-2B & 67.32\% & 88.77\% & 76.57\% & 89.99\% \\
    Cosmos-2B & 72.90\% & 86.96\% & 79.31\% & 91.65\% \\
    Vista & 71.38\% & 85.92\% & 77.98\% & 91.07\% \\
    V-JEPA2 & 74.71\% & 85.15\% & \textbf{79.59\%} & \textbf{91.96\%} \\
    \midrule
    \multicolumn{5}{@{}l}{\textbf{Lateral}} \\
    Qwen3-2B & 64.37\% & 90.36\% & 75.18\% & 89.01\% \\
    Cosmos-2B & 74.04\% & 86.38\% & \textbf{79.74\%} & \textbf{91.92\%} \\
    Vista & 66.87\% & 89.00\% & 76.37\% & 89.86\% \\
    V-JEPA2 & 74.22\% & 83.29\% & 78.49\% & 91.60\% \\
    \bottomrule
    \end{tabular*}
\end{table}

\subsection{Zero-Shot API Evaluation Protocol}
\label{sec:api_protocol}

Table~\ref{tab:vlm_results} includes six zero-shot API references.
All six use the full set of 25,967 Nexar validation clips without
task-specific fine-tuning. GPT-6-Astra, Claude-Opus-5.5, Gemini, Grok, and
Kimi retain the full clip when the history cutoff is unavailable or
nonpositive. For Gemini, Grok, and Kimi, empty or unparseable answers are
assigned to the unsafe class.

\section{Additional Analysis and Visualizations}
\label{sec:supplementary_visualizations}

\subsection{Safety Outcomes and Meta-Actions}

\begin{figure}[t]
    \centering
    \includegraphics[width=\columnwidth]{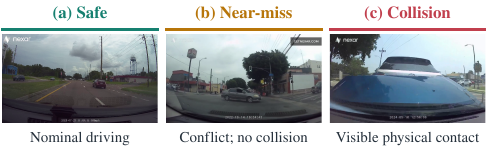}
    \caption{Multi-level driving safety on real Nexar examples: (a) safe, nominal driving; (b) near-miss, a hazardous interaction without a collision; and (c) collision, an event involving physical contact. Outcome frames are shown to illustrate the labels and are withheld from the predictive input.}
    \label{fig:multilevel-safety-examples}
\end{figure}

\begin{figure*}[t]
  \centering
  \includegraphics[width=\textwidth]{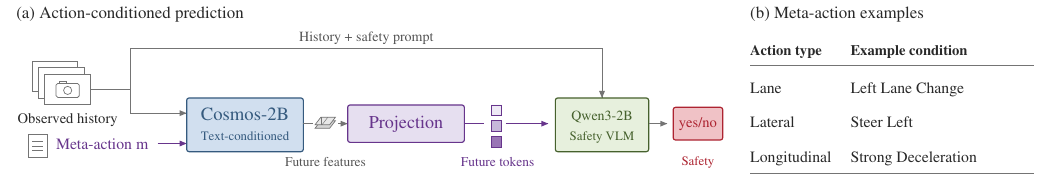}
  \caption{\textbf{Meta-action conditioning.} (a) Cosmos-2B receives observed history and one action description $m$. Projected future features enter Qwen3-2B along with the history and safety prompt. The VLM-only baseline appends $m$ to the Qwen3-2B prompt. (b) Example clip-level annotations; each action type uses a separately trained model. All observations precede the prediction cutoff. Feature glyphs are schematic.}
  \label{fig:04_context_and_supervision}
\end{figure*}

Figure~\ref{fig:multilevel-safety-examples} shows safe driving,
near-misses, and collisions using outcome frames withheld from the
predictor. Figure~\ref{fig:04_context_and_supervision} illustrates the
Cosmos and VLM-only conditioning routes for the meta-action extension in
Section~\ref{sec:method_meta_action}.

\subsection{Prediction Disagreements}
\label{sec:disagreement_analysis}

\paragraph{Paired evaluation.}
Figure~\ref{fig:disagreement-analysis} uses predictions for 25,949 unique
Nexar validation clips. We match predictions by sample ID, remove duplicates
from distributed-sampler padding, and check that safety labels and frame
windows match. This comparison uses separate paired runs from the full
25,967-clip evaluation in Table~\ref{tab:vlm_results}.
We use GPT-5.5 to label interactions and motion patterns from six
uniformly sampled frames per logged window.
These labels are used to group samples. Rescue and regression status comes
from the Nexar safety labels and the two models' predictions.

Tables~\ref{tab:interaction-disagreements} and
\ref{tab:motion-disagreements} give the counts in
Fig.~\ref{fig:disagreement-analysis} by interaction and motion, respectively.
Both cover the same 1,923 disagreements between Cosmos-2B + Qwen3-2B and
Qwen3-2B. Rescues correct baseline errors; regressions introduce new errors.
Net benefit is rescues minus regressions.

\paragraph{Safety-label breakdown.}
Of the 1,542 rescues, 1,503 are safe clips and 39 are unsafe. Of the
381 regressions, 147 are safe clips and 234 are unsafe. Fusion therefore
removes 1,356 false alarms but misses 195 more unsafe cases. Safe clips
make up 97.5\% of rescues.

\begin{table}[t]
    \centering
    \caption{Disagreements by primary visual interaction.}
    \label{tab:interaction-disagreements}
    \small
    \renewcommand{\arraystretch}{1.12}
    \setlength{\tabcolsep}{2pt}
    \begin{tabular*}{\columnwidth}{@{\extracolsep{\fill}}p{0.38\columnwidth}rrrr@{}}
        \toprule
        Interaction & Rescues & Regressions & \shortstack{Net\\benefit} & Total \\
        \midrule
        Lead vehicle                 & 525 & 111 & $+414$ & 636 \\
        Crossing vehicle             & 429 & 128 & $+301$ & 557 \\
        None/unclear                 & 213 & 41  & $+172$ & 254 \\
        Cut-in or merge              & 154 & 36  & $+118$ & 190 \\
        Pedestrian                   & 151 & 47  & $+104$ & 198 \\
        \shortstack[l]{Static obstacle/\\work zone} & 44 & 12 & $+32$ & 56 \\
        Cyclist                      & 17  & 4   & $+13$  & 21 \\
        \shortstack[l]{Oncoming/turning\\vehicle} & 9 & 2 & $+7$ & 11 \\
        \midrule
        \textbf{Total} & \textbf{1,542} & \textbf{381} &
        $\mathbf{+1,161}$ & \textbf{1,923} \\
        \bottomrule
    \end{tabular*}
\end{table}

\begin{table}[t]
    \centering
    \caption{Disagreements by visual motion pattern.}
    \label{tab:motion-disagreements}
    \small
    \renewcommand{\arraystretch}{1.12}
    \setlength{\tabcolsep}{2pt}
    \begin{tabular*}{\columnwidth}{@{\extracolsep{\fill}}lrrrr@{}}
        \toprule
        Motion & Rescues & Regressions & \shortstack{Net\\benefit} & Total \\
        \midrule
        Lane changes/merges    & 568 & 122 & $+446$ & 690 \\
        Crossing paths         & 464 & 145 & $+319$ & 609 \\
        Braking/stopping       & 295 & 62  & $+233$ & 357 \\
        Steady/unknown         & 99  & 24  & $+75$  & 123 \\
        Accelerating           & 75  & 17  & $+58$  & 92 \\
        Turning/cornering      & 41  & 11  & $+30$  & 52 \\
        \midrule
        \textbf{Total} & \textbf{1,542} & \textbf{381} &
        $\mathbf{+1,161}$ & \textbf{1,923} \\
        \bottomrule
    \end{tabular*}
\end{table}

\paragraph{Normalized disagreement analysis.}
We normalize each row in Tables~\ref{tab:interaction-disagreements}
and~\ref{tab:motion-disagreements} by its number of disagreements.
For category $c$, let $r_c$ and $g_c$
denote rescues and regressions, respectively, and let $n_c=r_c+g_c$.
We report rescue share $s_c$ and normalized net benefit $b_c$ as percentages:
\[
    s_c=\frac{r_c}{n_c}, \qquad
    b_c=\frac{r_c-g_c}{n_c}.
\]
The denominator includes only clips where the models disagree. Computing
accuracy gains for a whole category would also require the clips where
they agree.

Tables~\ref{tab:normalized-interaction-disagreements}
and~\ref{tab:normalized-motion-disagreements} report these normalized results.
Fusion is correct in 80.2\% of disagreements, and the normalized net benefit
is 60.4\%. Excluding none/unclear, lead vehicles have the highest rescue
share (82.5\%) and largest net gain ($+414$). Braking/stopping and lane
changes/merges have similar rescue shares (82.6\% and 82.3\%); lane
changes/merges have the largest motion-pattern net gain ($+446$).
None/unclear cases remain in the tables and overall totals.

\begin{table}[t]
    \centering
    \caption{Normalized disagreements by primary visual interaction.
    Percentages use the $n_c$ disagreement cases in each row.
    Bold marks the highest category value, excluding none/unclear.}
    \label{tab:normalized-interaction-disagreements}
    \small
    \renewcommand{\arraystretch}{1.12}
    \setlength{\tabcolsep}{2pt}
    \begin{tabular*}{\columnwidth}{@{\extracolsep{\fill}}p{0.38\columnwidth}rrr@{}}
        \toprule
        Interaction & $n_c$ & \shortstack{Rescue\\share (\%)} &
        \shortstack{Normalized\\net (\%)} \\
        \midrule
        Lead vehicle                 & 636 & \textbf{82.5} & \textbf{65.1} \\
        Crossing vehicle             & 557 & 77.0 & 54.0 \\
        None/unclear                 & 254 & 83.9 & 67.7 \\
        Cut-in or merge              & 190 & 81.1 & 62.1 \\
        Pedestrian                   & 198 & 76.3 & 52.5 \\
        \shortstack[l]{Static obstacle/\\work zone} & 56 & 78.6 & 57.1 \\
        Cyclist                      & 21 & 81.0 & 61.9 \\
        \shortstack[l]{Oncoming/turning\\vehicle} & 11 & 81.8 & 63.6 \\
        \midrule
        Overall & 1,923 & 80.2 & 60.4 \\
        \bottomrule
    \end{tabular*}
\end{table}

\begin{table}[t]
    \centering
    \caption{Normalized disagreements by visual motion pattern.
    Percentages use the $n_c$ disagreement cases in each row.
    Bold marks the highest category value.}
    \label{tab:normalized-motion-disagreements}
    \small
    \renewcommand{\arraystretch}{1.12}
    \setlength{\tabcolsep}{2pt}
    \begin{tabular*}{\columnwidth}{@{\extracolsep{\fill}}lrrr@{}}
        \toprule
        Motion & $n_c$ & \shortstack{Rescue\\share (\%)} &
        \shortstack{Normalized\\net (\%)} \\
        \midrule
        Lane changes/merges & 690 & 82.3 & 64.6 \\
        Crossing paths      & 609 & 76.2 & 52.4 \\
        Braking/stopping    & 357 & \textbf{82.6} & \textbf{65.3} \\
        Steady/unknown      & 123 & 80.5 & 61.0 \\
        Accelerating        & 92 & 81.5 & 63.0 \\
        Turning/cornering   & 52 & 78.8 & 57.7 \\
        \midrule
        Overall & 1,923 & 80.2 & 60.4 \\
        \bottomrule
    \end{tabular*}
\end{table}

\begin{figure*}[t]
    \centering
    \includegraphics[width=0.95\textwidth]{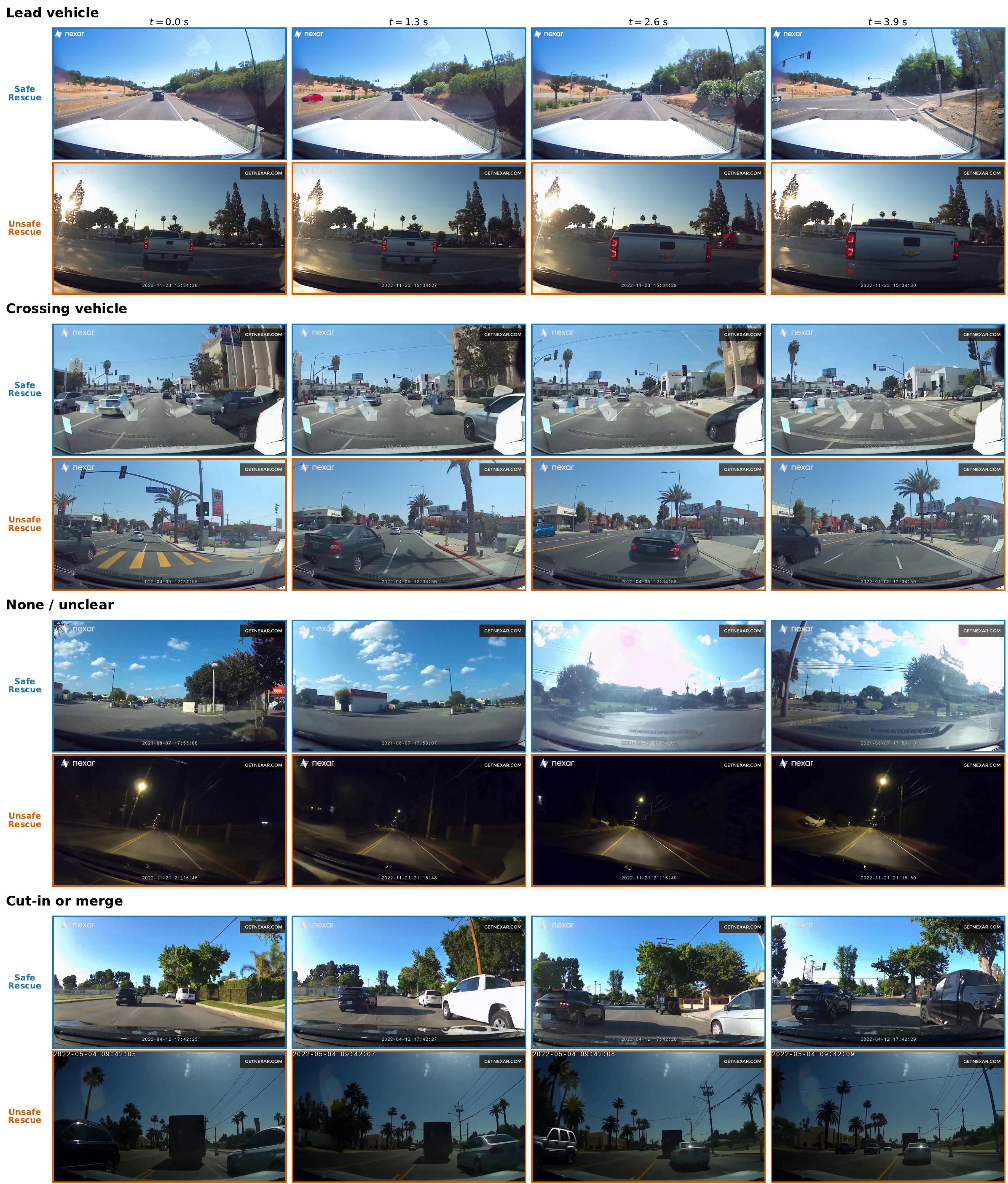}
    \caption{Representative safe (blue) and unsafe (orange) examples for
    lead-vehicle, crossing-vehicle, none/unclear, and cut-in/merge interactions.
    A rescue is a sample for which Qwen3-2B is incorrect and Cosmos-2B + Qwen3-2B is
    correct.}
    \label{fig:wm-vlm-interactions-1}
\end{figure*}

\begin{figure*}[t]
    \centering
    \includegraphics[width=0.95\textwidth]{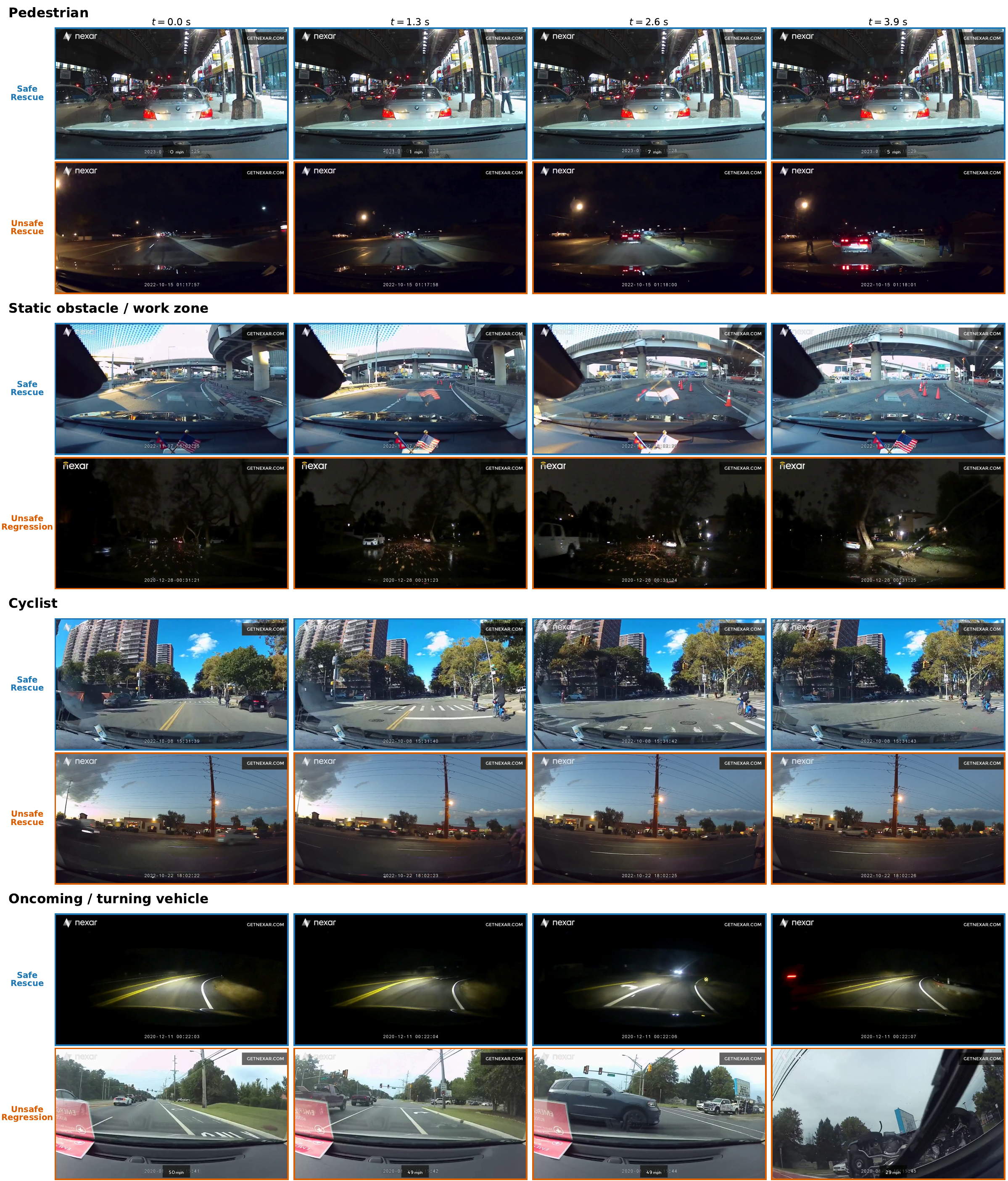}
    \caption{Representative safe (blue) and unsafe (orange) examples for
    pedestrian, static-obstacle/work-zone, cyclist, and
    oncoming/turning-vehicle interactions. The unsafe static-obstacle/work-zone
    and oncoming/turning examples are regressions; the others are rescues.}
    \label{fig:wm-vlm-interactions-2}
\end{figure*}

Figures~\ref{fig:wm-vlm-interactions-1} and
\ref{fig:wm-vlm-interactions-2} illustrate rescues and regressions across
these interaction types.

\clearpage

\section{Observed-History Encoder Features}
\label{sec:observed_encoder_ablation}

We crop each video to its observed history before extracting features
from the VAE encoder for Cosmos/Vista or the ViT encoder for V-JEPA2,
bypassing denoiser/predictor outputs and keeping the encoders frozen as in
the predictive systems. We spatially pool and temporally sample or
interpolate these features to 24, 8, and 16 tokens, respectively, and
jointly fine-tune a separate affine adapter and the full Qwen3-2B VLM
with the safety loss, using the same historical-image input and safety
question.

\begin{table}[ht]
    \centering
    \caption{Safety assessment with observed and predictive world-model
    features. All models use Qwen3-2B; metrics are percentages with unsafe
    as the positive class.}
    \label{tab:observed_encoder_ablation}
    \small
    \renewcommand{\arraystretch}{1.12}
    \setlength{\tabcolsep}{2pt}
    \begin{tabular*}{\columnwidth}{@{\extracolsep{\fill}}lrrrr@{}}
        \toprule
        Feature source &  P & R & F1 & Acc. \\
        \midrule
        VLM only &  54.60 & 94.20 & 69.10 & 91.50 \\
        \midrule
        \multicolumn{5}{@{}l}{\textbf{Cosmos-2B + Qwen3-2B}} \\
        Observed encoder &  54.79 & 94.77 & 69.44 & 91.60 \\
        Predictive &  73.90 & 86.70 & 79.80 & 95.60 \\
        \midrule
        \multicolumn{5}{@{}l}{\textbf{Vista + Qwen3-2B}} \\

        Observed encoder & 61.72 & 92.47 & 74.03 & 93.47 \\
        Predictive & 76.40 & 83.50 & 79.80 & 95.70 \\
        \midrule
        \multicolumn{5}{@{}l}{\textbf{V-JEPA2 + Qwen3-2B}} \\

        Observed encoder & 64.83 & 90.43 & 75.52 & 94.09 \\
        Predictive & 79.00 & 82.40 & 80.70 & 96.00 \\
        \bottomrule
    \end{tabular*}
\end{table}

Table~\ref{tab:observed_encoder_ablation} places the encoder
controls alongside the predictive results from Table~\ref{tab:vlm_results}.
The reported predictive models exceed their corresponding encoder
controls by 10.4, 5.8, and 5.2 pp in F1 for Cosmos, Vista, and V-JEPA2,
respectively, with higher precision and accuracy in every case.
Adding an observed WM representation alone does not reach the performance
of the reported predictive systems.

\end{document}